\documentclass{midl} 

\usepackage{mwe} 
\usepackage[nohyperlinks]{acronym}
\usepackage{multirow}
\usepackage{booktabs}
\usepackage{array}
\usepackage{float} 
\usepackage{tikz} 

\acrodef{mae}[MAE]{masked autoencoders}
\acrodef{vmae}[VideoMAE]{video masked autoencoder}
\acrodef{vmaep}[VideoMAE$^+$]{VideoMAE$^+$}
\acused{vmaep} 
\acrodef{la}[LA]{latent attention}
\acrodef{lamae}[\textbf{LA}MAE]{latent attention masked autoencoder}
\acrodef{vlamae}[\textbf{LA}VideoMAE]{latent attention video masked autoencoder}
\acrodef{vit}[ViT]{vision transformer}

\acrodef{maer}[MAE]{mean absolute error}
\acrodef{auroc}[AUROC]{area under the receiver operating characteristic curve}

\acrodef{lvef}[LVEF]{left ventricular ejection fraction}
\acrodef{mr}[MR]{mitral regurgitation}

\acrodef{tte}[TTE]{transthoracic echocardiography}

\acrodef{stcmask}[STC]{spatio-temporally chained}

\definecolor{mock}{HTML}{9c9c9c}

\jmlrvolume{-- Under Review}
\jmlryear{2027}
\jmlrworkshop{Full Paper -- MIDL 2027 submission}
\editors{Under Review for MIDL 2027}

\title[Many Views, but When?]{Many Views, but When? Fusing Echocardiography Views During or After Pretraining}

\midlauthor{%
\Name{Simon B{\"o}hi\nametag{$^{1}$}} \orcid{0009-0002-2780-057X} \Email{simon.boehi@unibas.ch}\\
\Name{Andrea Agostini\nametag{$^{2}$}}\\
\Name{Max Kr{\"a}henmann\nametag{$^{1}$}}\\
\Name{Julia E. Vogt\midlotherjointauthor\nametag{$^{2}$}}\\
\Name{Thomas M. Sutter\midlotherjointauthor\nametag{$^{2}$}}\\
\Name{Ece Ozkan\midljointauthortext{Shared senior authorship}\nametag{$^{1}$}}\\
\addr $^{1}$ Department of Biomedical Engineering, University of Basel, Switzerland\\
\addr $^{2}$ Department of Computer Science, ETH Zurich, Switzerland
}

\begin{document}
\setlength{\emergencystretch}{1.5em} 

\maketitle

\begin{abstract}
\acused{vmaep}\acused{vmae}\acused{lamae}
Cardiovascular diseases are the leading cause of death worldwide, and echocardiography is a cornerstone of their diagnosis. An echocardiography study consists of many videos that show the same heart from different views. In clinical practice, many diagnoses rely on the combined information of multiple views. 
Foundation models are now the state of the art for analysing these videos. However, they are pretrained on single images or videos. The views of a study are combined only later, when the model is adapted to a downstream task. Whether the views should be fused already during pretraining remains largely unexplored. 
To answer this, we propose \acs{vlamae}, a masked video autoencoder that fuses the videos of a study already during pretraining. As a single-view counterpart, we pretrain \acs{vmaep}, which differs only in the cross-view fusion. We compare fusion during pretraining with two common alternatives: fusing the views in a prediction head, and averaging per-video predictions at test time. 
We evaluate both models on MIMIC-IV-Echo, EchoNet-Pediatric and CAMUS. Pretrained only on public data, both outperform existing echocardiography foundation models when the prediction head can use all patch-level embeddings of all videos. In this setting, \acs{vlamae} performs on par with or better than \acs{vmaep}. Its main benefit lies in the single summary embedding (CLS token) that the encoder outputs per video, which becomes study-aware. 
For future echocardiography foundation models, we therefore recommend pretraining across the views of a study. At the same pretraining budget, it costs no accuracy and yields compact, study-aware embeddings that can be reused across tasks.
\end{abstract}
\acresetall
\acused{vmaep}\acused{vmae}\acused{lamae} 


\section{Introduction}

Cardiovascular diseases are the leading cause of mortality worldwide \cite{stark_global_2025}. Accurate assessment of cardiac structure and function is critical for diagnosis, risk stratification, and treatment planning \cite{ouyang_echonet-dynamic_2020}. Echocardiography is noninvasive, non-ionizing, widely available and portable. This makes it a cornerstone of cardiac imaging \cite{lang_recommendations_2015}.

Each echocardiography video shows the beating heart in only one imaging plane. No single view captures the full cardiac anatomy. A complete study therefore combines multiple videos acquired at different probe positions and orientations \cite{mitchell_guidelines_2019}. Different clinical measurements rely on different views, and many require more than one.
For example, \ac{lvef} and left atrial size are both assessed from the apical four- and two-chamber views \cite{lang_recommendations_2015}, while mitral regurgitation grading integrates colour Doppler of the regurgitant jet from parasternal and apical views \cite{zoghbi_recommendations_2017}.

Following the success of foundation models in language and vision \cite{bommasani_opportunities_2021}, many echocardiography foundation models have been proposed \cite{christensen_echoclip_2024,holste_panecho_2025,kim_echofm_2025,zhang_echovisionfm_2026,vukadinovic_echoprime_2026,munim_echojepa_2026}. They learn general-purpose representations from large datasets. These representations achieve state-of-the-art results on many downstream tasks, such as detecting aortic stenosis or reduced right ventricular function and estimating pulmonary artery pressure \cite{vukadinovic_echoprime_2026, christensen_echoclip_2024}.
A key question for these models is how to combine the videos of a study.
\citet{vukadinovic_echoprime_2026} show that using all videos of a study outperforms using a single video or a single frame.
However, existing models treat each video as independent during pretraining. They combine the views only afterwards, when they are adapted to a downstream task. Pretraining across the videos of a study remains largely unexplored.
It is therefore unclear at which stage the views are best combined: by ensembling predictions at test time, in a prediction head trained on the frozen encoder, or already during pretraining.

In this work, we propose \ac{vlamae}, a masked video autoencoder that fuses the videos of a study already during pretraining (\figureref{fig:fusion_stages}a, b). It combines \ac{vmae}~\cite{tong_videomae_2022} with \ac{lamae}~\cite{agostini_lamae_2026}. As a single-view counterpart, we pretrain \ac{vmaep}, which extends \ac{vmae} with existing adaptations to echocardiography~\cite{zhou_mamba3d_2025,kim_echofm_2025,agostini_lamae_2026}. \ac{vlamae} uses the same adaptations, so the two models differ only in cross-view fusion. We compare fusion during pretraining against two alternatives: a prediction head (attentive probe) that is trained to fuse the views (\figureref{fig:fusion_stages}c), and ensembling of per-video predictions at test time (\figureref{fig:fusion_stages}d). Our contributions are:
\begin{itemize}\setlength{\itemsep}{0pt}\setlength{\parsep}{0pt}
    \item \ac{vlamae}, which fuses the views of a study during pretraining, and its single-view counterpart \ac{vmaep}.
    \item A systematic comparison of view fusion at test time, in the probe and during pretraining on 12 tasks from three datasets.
    \item A benchmark against EchoPrime~\cite{vukadinovic_echoprime_2026}, EchoJEPA~\cite{munim_echojepa_2026} and EchoFM~\cite{kim_echofm_2025}. Pretrained on public data only, our encoders outperform them when probed over all tokens.\footnote{Code and checkpoints will be released upon acceptance.} 
    \item Guidance for future echocardiography foundation models on which stage of view fusion to use in which setting.
\end{itemize}

\begin{figure}[htbp]
\floatconts
{fig:fusion_stages}
{\caption{\textbf{Stages at which the views of a study can be fused.} (a, b) The pretrained encoder fuses the views. Its per-video embeddings are then ensembled at test time (a) or combined by a probe (b). (c) A probe on a frozen single-view encoder combines all videos of a study. (d) At test time, the per-video predictions of a frozen single-view encoder are ensembled.}}
{\input{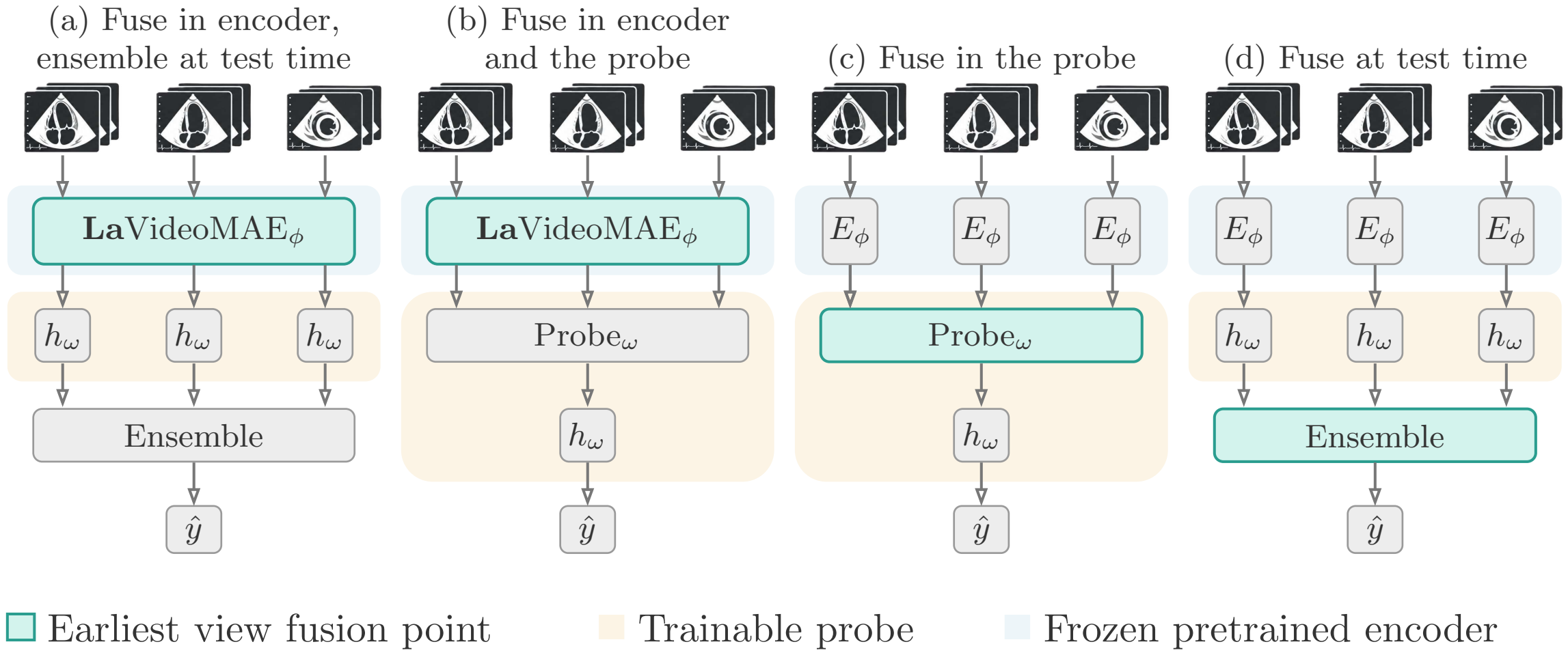}}
\end{figure}

\section{Related Work}

\paragraph{Self-supervised learning for echocardiography.}
Self-supervised approaches for echocardiography fall into three families. Vision-language models align echocardiograms with cardiologist reports. EchoCLIP~\cite{christensen_echoclip_2024} aligns single frames and \citet{takizawa_videoclip_2025} align full videos with the reports. EchoPrime~\cite{vukadinovic_echoprime_2026} scales this to over 12 million videos. Self-distillation methods match the representations of a teacher model. EchoApex~\cite{amadou_echoapex_2024} and EchoDino~\cite{cheng_echodino_2026} adapt DINOv2 and DINOv3 to echocardiography frames. EchoJEPA~\cite{munim_echojepa_2026} applies V-JEPA~\cite{bardes_vjepa_2024} to 18 million videos. Masked autoencoders reconstruct masked pixels. Echo-Vision-FM~\cite{zhang_echovisionfm_2026} pretrains masked video autoencoders, and EchoFM~\cite{kim_echofm_2025} adds a periodic contrastive loss that exploits the cardiac cycle. Our models belong to this family. 

\paragraph{Aggregating views downstream.}
Most echocardiography foundation models combine the videos of a study only after pretraining.
The simplest approach averages per-video predictions at inference, as in PanEcho~\cite{holste_panecho_2025}.
EchoPrime~\cite{vukadinovic_echoprime_2026} weights video embeddings according to their view and the anatomical structure of interest. EchoJEPA~\cite{munim_echojepa_2026} trains an attentive probe over the patch tokens of all videos of a study.
These strategies differ in whether the aggregation is learned and in how much of each video's representation it accesses, from a single embedding per video to all patch tokens. Our three aggregation heads cover this range (\sectionref{sec:method_agg}).

\paragraph{Multi-view pretraining.}
Pretraining jointly on multiple views or modalities of the same subject has been applied successfully in several domains. 
For natural images, MultiMAE~\cite{bachmann_multimae_2022} passes several masked input modalities to a shared encoder and improves transfer to downstream tasks. 
For cardiac magnetic resonance imaging, CineMA~\cite{fu_cinema_2026} adopts MultiMAE to handle multiple views. CARDIAC-FM~\cite{li_cardiacfm_2026} pretrains a similar model alongside ECG.
In pathology, Prov-GigaPath~\cite{xu_gigapath_2024} combines individual image tiles into a whole-slide representation during pretraining. \Ac{lamae}~\cite{agostini_lamae_2026} exchanges information both across and within the modalities of a hospital stay through a shared latent attention block during pretraining.
In echocardiography, however, study-level pretraining remains largely unexplored. The existing evidence is fragmented. \citet{huang_samil_2023} show that contrastive pretraining on whole studies outperforms image-level pretraining for aortic stenosis detection, and \citet{ruiperezcampillo_mmvmvae_2025} show that a multi-view variational autoencoder outperforms single-view variants for pulmonary hypertension in newborns. Echo2ECG~\cite{liman_echo2ecg_2026} and the multi-view encoder (MVE) of \citet{tohyama_mve_2026} aggregate view embeddings into study embeddings during self-supervised training. However, they build on frozen video encoders, so the video representations themselves are never learned across views. \ac{vlamae} instead learns the video representations jointly across the videos of a study.

\section{Method}\label{sec:method}

\sectionref{sec:method_vmae} details our single-view model \ac{vmaep}. \sectionref{sec:method_vlamae} extends it to \ac{vlamae}, which fuses the views during pretraining. \sectionref{sec:method_agg} describes the aggregation heads that fuse the views at test time and in the probe.

\paragraph{Problem setup.}
We define an echocardiography dataset as a collection of $N$ studies $\mathcal{D} = \{S^1, \ldots, S^N\}$. A study $S^i = \{\mathbf{v}^{i}_1, \ldots, \mathbf{v}^i_{M^i}\}$ is an unordered set of $M^i$ videos. Each video shows the heart from one view. A study usually covers several views, often with more than one video per view type. For simplicity, we drop the superscript $i$ when it is clear from context.

\subsection{\ac{vmaep}: Single-View Model}\label{sec:method_vmae}
\ac{vmaep} follows \ac{vmae}~\cite{tong_videomae_2022} with three main modifications, which \ac{vlamae} shares: masking adapted to ultrasound~\cite{kim_echofm_2025,zhou_mamba3d_2025,zhang_echovisionfm_2026,agostini_lamae_2026}, learned view-type embeddings, and a CLS token that is passed to the decoder.
To measure the effect of these modifications, we also pretrain the original \ac{vmae} (\appendixref{app:vanilla}).

\paragraph{Encoder, decoder and objective.}
From each video $\mathbf{v}$, we take a window of 32 consecutive frames at a random offset and sample 16 evenly spaced frames from it, giving a clip $\mathbf{x} \in \mathbb{R}^{16 \times 3 \times H \times W}$. We use an encoder $E_\phi$ and a decoder $D_\psi$ with tubelets of size $2 \times 14 \times 14$. Each patch token receives a learned positional embedding and a learned view-type embedding. The view types are predicted by the view classifier of EchoPrime~\cite{vukadinovic_echoprime_2026}. A learnable CLS token is prepended. Given a masking operator $\mathcal{M}$, the encoder processes only the visible tokens, $(\mathbf{c}, \mathbf{z}) = E_\phi(\mathcal{M}(\mathbf{x}))$. Here, $\mathbf{c}$ is the CLS embedding and $\mathbf{z}$ are the visible patch embeddings. The decoder reconstructs the clip as $\hat{\mathbf{x}} = D_\psi([\,\mathbf{c};\, \mathbf{z};\, \mathbf{m}\,])$, where $\mathbf{m}$ denotes the mask tokens. The loss is the mean squared error between $\mathbf{x}$ and $\hat{\mathbf{x}}$ over the masked tokens.

\paragraph{Masking.} 
We combine \ac{stcmask} masking~\cite{zhou_mamba3d_2025} with frame dropping~\cite{agostini_lamae_2026}, which removes complete temporal slices of a clip. \ac{stcmask} masking masks tokens in blocks of $\gamma_s \times \gamma_s$ in space and $\gamma_t$ in time. The settings are given in \appendixref{app:pretraining}.

\subsection{\ac{vlamae}: Fusion During Pretraining}\label{sec:method_vlamae}
To fuse views during pretraining, we propose \ac{vlamae}, which extends \ac{vmaep} with a \ac{la} block of \ac{lamae}~\cite{agostini_lamae_2026} (\figureref{fig:overview}). We sample $K$ videos per study and encode each clip $\mathbf{x}_k$ independently with the shared encoder, giving $(\mathbf{c}_k, \mathbf{z}_k)$. The CLS tokens of all $K$ clips are then passed to the \ac{la} block, together with one additional learnable token. The \ac{la} block is a single transformer layer that applies self-attention across these tokens. Each CLS token can thus draw on information from the other videos of the study:
\begin{equation}
    (\mathbf{c}'_1, \ldots, \mathbf{c}'_K) = \mathrm{LA}_\theta(\mathbf{c}_1, \ldots, \mathbf{c}_K).
\end{equation}
The decoder reconstructs each clip from its own visible patch embeddings and its updated CLS token, $\hat{\mathbf{x}}_k = D_\psi([\,\mathbf{c}'_k;\, \mathbf{z}_k;\, \mathbf{m}\,])$. The loss is averaged over the $K$ clips. Information from other views can reach the reconstruction of clip $k$ only through $\mathbf{c}'_k$. Unlike \ac{lamae}, we route only the CLS tokens through \ac{la}, so that the encoder is identical to that of \ac{vmaep}. Removing the \ac{la} block ($\mathbf{c}'_k = \mathbf{c}_k$) recovers the \ac{vmaep} architecture.

\begin{figure}[htbp]
\floatconts
{fig:overview}
{\caption{\textbf{\ac{vlamae} architecture.} Clips from several videos of a study are masked and encoded independently by a shared encoder. The \ac{la} block exchanges information between their CLS tokens. Each clip is then reconstructed from its own patch embeddings and its updated CLS token.}}
{\input{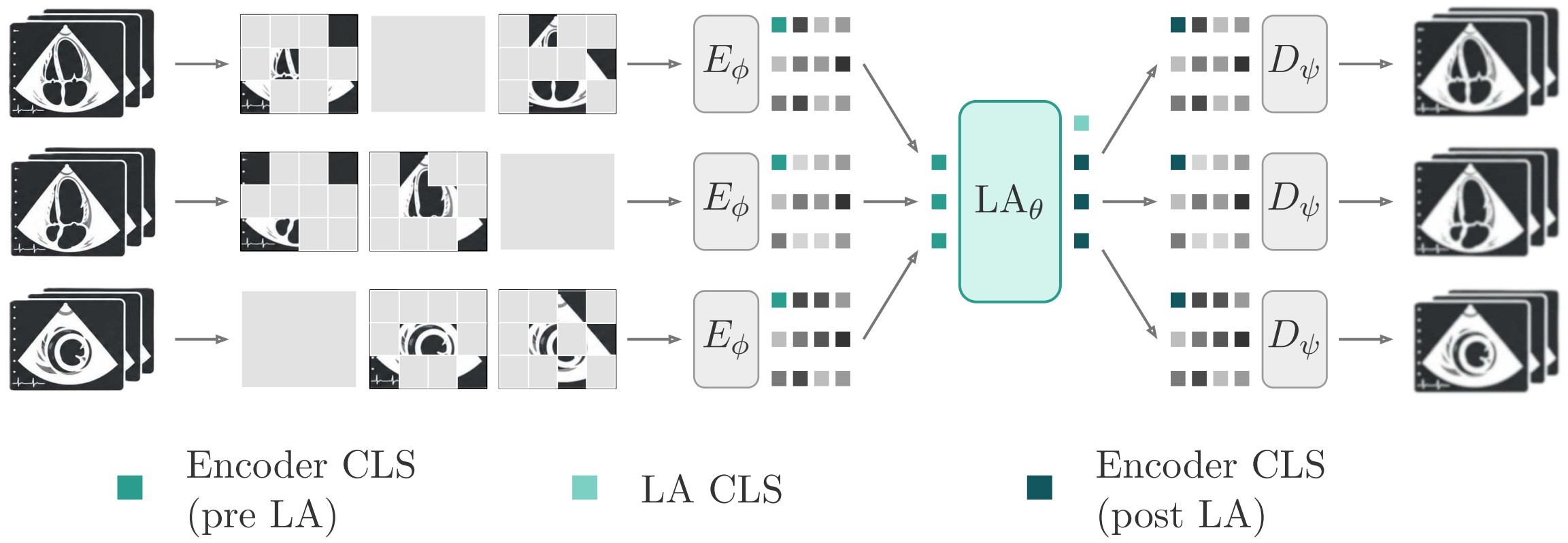}}
\end{figure}


\subsection{Fusion at Test Time and in the Probe}\label{sec:method_agg}
After pretraining, the encoder is frozen and each video $\mathbf{v}_j$ of a study, $j = 1, \ldots, M$, yields patch embeddings $\mathbf{z}_j$ and a per-video embedding $\mathbf{e}_j$, where $\mathbf{e}_j := \mathbf{c}_j$ for single-view encoders, and $\mathbf{e}_j := \mathbf{c}'_j$ for \ac{vlamae} (\sectionref{sec:method_vlamae}). For \ac{vlamae}, $\mathbf{e}_j$ already carries cross-view information before any probe is applied. Note that $M$ generally differs from the number of views $K$ seen during pretraining.

We compare three aggregation heads that are increasingly flexible in how they combine the videos of a study into a prediction $\hat{y}$ for one downstream task. The ensemble fuses the views at test time (\figureref{fig:fusion_stages}a, d). The two attentive probes learn to fuse them (\figureref{fig:fusion_stages}b, c). We write $h_\omega(\cdot)$ for a linear prediction layer and $\mathrm{Probe}_\omega(\cdot)$ for an attentive probe, a single cross-attention layer~\cite{vaswani_attention_2017} with one learnable query. $\omega$ denotes the trainable parameters of the head.

\paragraph{Ensemble.}
A linear layer is applied to each per-video embedding, and the per-video predictions are averaged, $\hat{y} = \frac{1}{M}\sum_{j} h_\omega(\mathbf{e}_j)$. This corresponds to linear probing of each video.

\paragraph{Attentive probe over CLS tokens.}
The probe learns a weighting of the per-video embeddings of all videos, $\hat{y} = h_\omega\big(\mathrm{Probe}_\omega(\mathbf{e}_1, \ldots, \mathbf{e}_M)\big)$.

\paragraph{Attentive probe over all tokens.}
The probe attends to the per-video and patch embeddings of all videos jointly, $\hat{y} = h_\omega\big(\mathrm{Probe}_\omega(\mathbf{e}_1, \mathbf{z}_1, \ldots, \mathbf{e}_M, \mathbf{z}_M)\big)$.
\section{Experimental Setup}\label{sec:setup}

\subsection{Data}\label{sec:data}
All tasks are defined per study: the model receives several videos of one study and makes a single prediction.
We pretrain on MIMIC-IV-Echo~\cite{gow_mimic-iv-echo_2026,gow_mimic-iv-echo_scidata_2026}, the largest public dataset of complete \ac{tte} studies (7{,}243 studies, 289{,}821 videos). We split it by patient into train, validation and test sets. Pretraining uses only the train split. We keep B-mode and colour Doppler videos and discard still images, spectral Doppler and M-mode. Splits and preprocessing are detailed in \appendixref{app:preprocessing}. As downstream tasks on MIMIC-IV-Echo, we use \ac{lvef} regression and nine of the binary findings that EchoPrime~\cite{vukadinovic_echoprime_2026} evaluates. These are the findings with at least 30 positive cases in both the validation and test sets (\appendixref{app:mimic_tasks}).
We additionally regress \ac{lvef} on two public datasets with two views per study. EchoNet-Pediatric~\cite{reddy_echonet-peds_2023} contains apical four-chamber and parasternal short-axis videos of children. CAMUS~\cite{leclerc_camus_2019} contains apical two- and four-chamber videos.

\subsection{Pretraining}
We pretrain \ac{vmaep} with one view and \ac{vlamae} with $K \in \{2, 4, 8\}$ views on the MIMIC-IV-Echo train split. Unless stated otherwise, \ac{vlamae} refers to $K = 8$. Both use a base-size \ac{vit} encoder trained from scratch on clips of 16 frames and share the same recipe (\appendixref{app:pretraining}). To isolate the effect of multi-view pretraining from the number of videos seen, we keep the product of $K$ and batch size constant and train all models for the same number of steps. Every model thus sees the same number of videos per step and in total, and each video has the same expected number of draws (\appendixref{app:sampling}). The compute cost is also similar at about 166 GPU hours for \ac{vmaep} and 109--178 for \ac{vlamae}.

\paragraph{Controls.}
We train a control model for \ac{vlamae} on a \emph{shuffled} version of the dataset, $\mathcal{D}^{\text{shuffle}}$. In it, the videos are randomly reassigned across studies within each view type. This preserves the number of studies, the number of videos per study and the view-type composition of each study, but the videos of a study no longer show the same heart (\appendixref{app:shuffle}). 

\paragraph{Baselines.}
We compare against EchoPrime~\cite{vukadinovic_echoprime_2026}, EchoJEPA~\cite{munim_echojepa_2026} and EchoFM~\cite{kim_echofm_2025}. EchoPrime is an MViTv2-S trained with text reports on 12M private videos. EchoJEPA is a ViT-L trained on all of MIMIC-IV-Echo, including our test split. EchoFM is a ViT-L trained on 103K private videos (\appendixref{app:finetuning}). They differ from \ac{vmaep} and \ac{vlamae} in backbone, pretraining objective and data, so they serve as reference points rather than controlled comparisons.

\subsection{Evaluation Protocol}\label{sec:eval}
We freeze all encoders and train only the aggregation heads (\sectionref{sec:method_agg}). Every encoder is evaluated with all three heads and the same protocol. EchoJEPA and EchoFM have no CLS token, so we use the mean of their patch tokens instead. EchoPrime emits a single embedding per video, which we treat as its CLS token. It has no patch tokens, so the attentive probe over all tokens does not apply. 
When training the heads (probing), each study is represented by 8 videos for MIMIC-IV-Echo and 2 for EchoNet-Pediatric and CAMUS. At test time, each study is scored once with all its videos, up to 54 on MIMIC-IV-Echo. This cap covers all videos for 90\% of test studies. For every model, task and head, we tune the learning rate in the same way. We train with the same three learning rates and three seeds each. We then select the learning rate with the lowest mean validation loss and report the test mean $\pm$ std over its three seeds (\appendixref{app:finetuning}).

\section{Results}\label{sec:results}
Our results show three main findings. First, when the probe can attend to all tokens, multi-view pretraining brings only small gains, but it makes the per-video CLS tokens much more informative (\sectionref{sec:exp_benchmark}). Second, this benefit is largest when the head is trained on only one or two videos per study. With ensembling, two pretraining views per study already provide most of the gain (\sectionref{sec:exp_views}). Third, the benefit requires that the exchanged videos come from the same study (\sectionref{sec:exp_controls}).

\subsection{Multi-View Pretraining Mainly Improves the CLS Token}\label{sec:exp_benchmark}
We compare all encoders under the three aggregation heads. Single- and multi-view pretraining perform similarly when the head can attend to all tokens, but differ clearly when each video is represented only by its CLS token.

\begin{table}[t]
\floatconts
  {tab:baselines}%
  {\caption{
    \textbf{Comparison to baselines, each model with its best aggregation head.} 9 findings: mean \acs{auroc} (\%) over the nine MIMIC-IV-Echo findings. \ac{lvef}: $R^2$, mean $\pm$ std over 3 seeds.}}%
  {\footnotesize\setlength{\tabcolsep}{2.5pt}
    \begin{tabular}{llcccc}
      \toprule
      \bfseries Model & \bfseries Aggregation & \bfseries MIMIC & \bfseries MIMIC & \bfseries Pediatric & \bfseries CAMUS\\
      & & 9 findings & \ac{lvef} & \ac{lvef} & \ac{lvef}\\
      \midrule
      EchoPrime & Attn.\ probe (CLS) & 89.7 & 0.751 $\pm$ 0.007 & 0.733 $\pm$ 0.002 & 0.416 $\pm$ 0.030 \\
      EchoJEPA & Attn.\ probe (all) & 91.7 & 0.771 $\pm$ 0.009 & 0.709 $\pm$ 0.013 & 0.668 $\pm$ 0.023 \\
      EchoFM & Attn.\ probe (all) & 88.6 & 0.717 $\pm$ 0.014 & 0.674 $\pm$ 0.016 & 0.638 $\pm$ 0.015 \\
      \midrule
      \ac{vmaep} & Attn.\ probe (all) & 92.4 & 0.786 $\pm$ 0.003 & 0.756 $\pm$ 0.003 & \textbf{0.714 $\pm$ 0.021} \\
      \ac{vlamae} & Attn.\ probe (all) & \textbf{93.3} & \textbf{0.787 $\pm$ 0.003} & \textbf{0.779 $\pm$ 0.004} & 0.702 $\pm$ 0.028 \\
      \bottomrule
    \end{tabular}
  }
\end{table}

\begin{figure}[t]
\floatconts
  {fig:spider}
  {\caption{Per-task results of the frozen encoders for each aggregation head (\acs{auroc} for findings, $R^2$ for \ac{lvef}). EchoPrime has no patch tokens, so the attentive probe over all tokens does not apply.}}
  {\includegraphics[width=\linewidth]{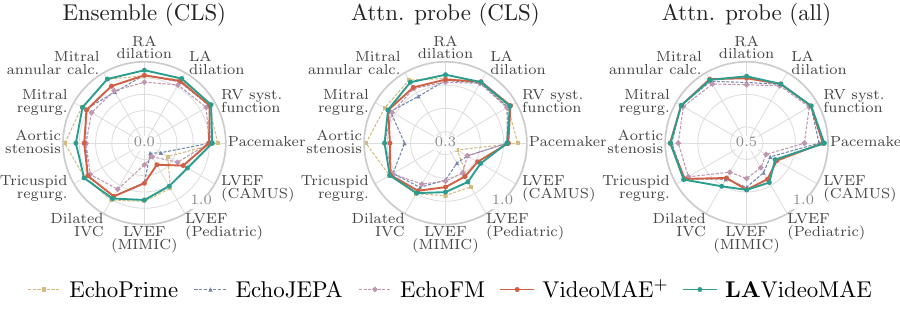}}
\end{figure}

\paragraph{Single- and multi-view pretraining yield similar overall performance.}
\tableref{tab:baselines} reports each model with its best aggregation head, and \figureref{fig:spider} shows all tasks for each head (complete results in \appendixref{app:per_task}). With the attentive probe over all tokens, \ac{vmaep} and \ac{vlamae} outperform all baselines on the four summary metrics. This holds even though EchoJEPA uses a larger backbone and was pretrained on all of MIMIC-IV-Echo. \ac{vlamae} is on par with or better than \ac{vmaep}. It improves the mean \ac{auroc} by 0.9 points, mostly due to dilated IVC ($+5.9$ points), and the EchoNet-Pediatric $R^2$ by 0.023. On all other tasks, the two models differ by at most 1.2 \ac{auroc} points or 0.012 $R^2$.

\paragraph{Multi-view pretraining yields better CLS tokens.}
The picture changes when each video is represented only by its CLS token. EchoPrime has the strongest CLS tokens overall. This is expected, because its video embedding was trained against the text reports of 12 million videos for exactly this purpose. Without any text and without an objective specific to the CLS token, \ac{vlamae} comes close. With CLS ensembling (\figureref{fig:fusion_stages}a), it reaches an \ac{lvef} $R^2$ of 0.698 vs.\ 0.715 on MIMIC-IV-Echo and a mean \ac{auroc} of 87.4 vs.\ 88.6. It matches or beats EchoPrime on 6 of the 12 tasks and clearly surpasses it on CAMUS (0.611 vs.\ 0.331). \ac{vmaep} and the self-supervised baselines fall far behind in this setting (MIMIC-IV-Echo \ac{lvef} $R^2$ 0.27--0.49, mean \ac{auroc} 76.4--81.8), and \ac{vlamae} beats \ac{vmaep} on all 12 tasks. The original \ac{vmae} performs similarly to \ac{vmaep} on \ac{lvef} (\appendixref{app:vanilla}), so the gain comes from multi-view pretraining, not from the modifications both models share. When an attentive probe fuses the CLS tokens, the gap between \ac{vmaep} and \ac{vlamae} narrows but remains (mean \ac{auroc} 85.2 vs.\ 86.8, \ac{lvef} $R^2$ 0.678 vs.\ 0.721).

\subsection{Pretraining Views vs.\ Probing Views}\label{sec:exp_views}

We next vary the number of views independently in pretraining and probing. We focus on three tasks that are assessed clinically from multiple views: MIMIC-IV-Echo \ac{lvef}, left atrial dilation and mitral regurgitation.

\begin{figure}[t]
\floatconts
  {fig:grid}
  {\caption{MIMIC-IV-Echo \ac{lvef} ($R^2$) of \ac{vmaep} and \ac{vlamae} (2, 4 or 8 pretraining views) over the number of probing views, for all three aggregation heads (columns). Left atrial dilation and mitral regurgitation are shown in \appendixref{app:viewgrid}. Error bars: std over 3 seeds.}}
  {\includegraphics[width=\linewidth, trim=0 0 0 0, clip]{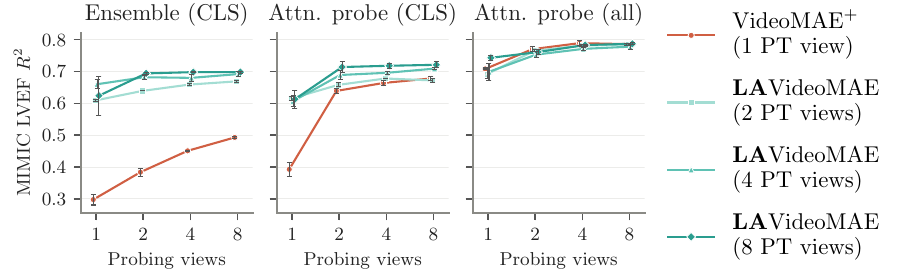}}
\end{figure}

Multi-view pretraining helps most when the head cannot learn to fuse views, as with ensembling (\figureref{fig:grid}, left). This holds even with a single probing view, where the head never sees cross-view CLS tokens during probing. Two pretraining views already provide most of the gain. With eight probing views, \ac{vlamae}-2 reaches an \ac{lvef} $R^2$ of 0.669, compared with 0.493 for \ac{vmaep} and 0.698 for \ac{vlamae}-8. The curves of \ac{vlamae} are also flatter than those of \ac{vmaep}. This suggests that many useful cross-view interactions are already learned during pretraining.

The two attentive probes confirm the findings of \sectionref{sec:exp_benchmark} (\figureref{fig:grid}, middle and right). With the probe over CLS tokens, \ac{vmaep} largely catches up once it is probed with several views, but a gap remains for \ac{lvef} ($+0.043$ $R^2$ for \ac{vlamae}-8 at eight probing views). With the probe over all tokens, the two models perform on par (within $\pm 0.02$) for all tasks and numbers of probing views. The only exception is \ac{lvef} with a single probing view ($+0.035$ for \ac{vlamae}-8).

\subsection{The CLS Effect Requires Views of the Same Study}\label{sec:exp_controls}

We pretrain \ac{vlamae}-8 on $\mathcal{D}^{\text{shuffle}}$ (\sectionref{sec:setup}), so that the CLS tokens passed to the \ac{la} block come from different patients. Probing and testing use the original studies. On MIMIC-IV-Echo with eight probing views, the CLS tokens of this model carry no information about \ac{lvef} (\tableref{tab:controls} in \appendixref{app:shuffle}). The $R^2$ drops from 0.698 to $-0.003$ with ensembling and from 0.721 to $-0.006$ with the attentive probe over CLS tokens. The patch tokens bypass the \ac{la} block. With them, the attentive probe over all tokens recovers almost the full performance (0.782 vs.\ 0.787). The study-aware CLS token thus requires that the \ac{la} block combines views of the same heart.
\section{Discussion and Conclusion}\label{sec:discussion}

\paragraph{Where to fuse the views.}
If the probe can attend to all tokens of all videos, fusing the views in the probe is enough. Fusion during pretraining pays off when each video has to be summarised by a single embedding. In our setup, the frozen encoder dominates the cost of probing, so probing all tokens adds little compute or memory. Single embeddings matter when they are computed once and reused. A CLS embedding is about 2000 times smaller than the patch tokens of a video. It can be stored for a whole archive and reused across tasks without running the encoder again. Multi-view pretraining also does not require studies with many videos, since two pretraining views already provide most of the gain (\sectionref{sec:exp_views}).

\paragraph{What multi-view pretraining changes.}
It barely changes the patch tokens, but it changes what the CLS token encodes. This requires that the exchanged views come from the same study (\sectionref{sec:exp_controls}). The effect might be analogous to EchoPrime, whose per-video embeddings become study-aware because they are trained against the report of the whole study. Multi-view pretraining obtains a similar effect from the videos alone. We discuss the limitations of our study in \appendixref{app:limitations}.

\paragraph{Conclusion.}
Current echocardiography foundation models are pretrained on single videos and combine the views of a study only afterwards. We asked whether fusing the views already during pretraining pays off. To answer this, we proposed \ac{vlamae} and compared it with fusion in the probe and at test time, using an otherwise identical single-view model. Pretrained only on public data, our encoders outperform existing echocardiography foundation models when probed over all tokens. At a matched pretraining budget, multi-view pretraining costs no accuracy and gains a little on some tasks. Its main benefit lies in the per-video CLS token, which becomes study-aware if the exchanged views show the same heart. If the probe can attend to all tokens, fusing the views in the probe is enough. For future echocardiography foundation models, we nevertheless recommend pretraining across the views of a study. It comes at no cost in accuracy and yields compact, study-aware embeddings. These can be stored for entire archives and reused across tasks without running the encoder again.

\clearpage  
\midlacknowledgments{
SB and MK are supported by the Basel Research Center for Child Health (BRCCH).
AA is supported by the Swiss AI project “Beyond Signals and Structure: Enabling Generalizable Multimodal Cardiopulmonary AI” under contract number SNAI000046. 
This work was supported by computational resources provided by the Swiss National Supercomputing Centre (CSCS) under the Alps infrastructure through the Swiss AI Initiative (project ID aa012).
}

\bibliography{midl-samplebibliography}

\appendix


\section{Pretraining details}\label{app:pretraining}
We train \ac{vmaep} and \ac{vlamae} from scratch with the same recipe. They differ only in the number of views $K$, the batch size in studies (\tableref{tab:pt-settings}) and the \ac{la} block. Studies with fewer than $K$ videos contribute all their videos. The remaining slots are padded and masked, so they enter neither the loss nor the \ac{la} block.

The encoder is a \ac{vit}-B with tubelets of size $2 \times 14 \times 14$ and one CLS token per clip. All patch tokens receive learned positional and view-type embeddings. The \ac{la} block is one transformer layer (width 768, 12 heads, MLP ratio 4) over the $K$ CLS tokens and one additional learnable token. The decoder has depth 4. We use \ac{stcmask} masking with $\gamma_s = 2$, $\gamma_t = 4$ and a masking ratio of 87.5\%, and drop 2--4 of the 8 temporal tubelets per clip, while keeping the total number of visible tokens constant. As augmentation, we apply random resized crops (scale 0.6--1.0, aspect ratio 0.9--1.1) and brightness jitter of 0.2 with probability 0.8, and replace the view label with ``unknown'' with probability 0.1. We train with AdamW ($\beta = (0.9, 0.999)$, weight decay 0.05, gradient clipping 1.0) and a constant learning rate of $3 \times 10^{-4}$ without warmup or decay, on 16 NVIDIA GH200 GPUs (4 nodes with 4 GPUs each) in bf16 mixed precision, and use the checkpoint after 45k steps.

\begin{table}[htbp]
\newcommand{\twoline}[1]{\bfseries\begin{tabular}[b]{@{}r@{}}#1\end{tabular}}
\floatconts
  {tab:pt-settings}%
  {\caption{Pretraining settings. Batch size is given in number of studies. All models are evaluated after 45k steps. GPU-h: GPU hours up to 45k steps on 16 NVIDIA GH200 GPUs.}}%
  {\footnotesize
  \begin{tabular}{@{}lrrrrrr@{}}
  \twoline{Model} & \twoline{Views} & \twoline{Batch\\size} & \twoline{Videos/\\step} & \twoline{Total\\steps} & \twoline{Total\\videos} & \twoline{GPU-h}\\
  \toprule
  \ac{vmaep}   & 1 & 768 & 768 & 45k & $\approx 35$M & $\approx 166$\\
  \ac{vlamae} & 2 & 384 & 768 & 45k & $\approx 35$M & $\approx 178$\\
  \ac{vlamae} & 4 & 192 & 768 & 45k & $\approx 35$M & $\approx 158$\\
  \ac{vlamae} & 8 & 96  & 768 & 45k & $\approx 35$M & $\approx 109$\\
  \bottomrule
  \end{tabular}}
\end{table}

\subsection{Video sampling during pretraining}\label{app:sampling}
We show that the expected number of draws per video during pretraining remains constant across all pretraining strategies in \tableref{tab:pt-settings}.

Each epoch visits the studies in a new random order, in batches of $B$ studies, and drops the incomplete last batch. An epoch therefore has $s = \lfloor |\mathcal{D}|/B \rfloor$ steps, and a study is drawn in it with probability $sB/|\mathcal{D}|$. Training stops after a fixed number of steps, which we write as $\text{\#steps} = E s + R$ with $E$ complete epochs and $R < s$ remaining steps. The remaining steps form the beginning of another epoch, in which a study is drawn with probability $RB/|\mathcal{D}|$. The expected number of times a study $S^i$ gets sampled is thus
\begin{equation}
  \mathbb{E}[\text{draws of } S^i] = E \frac{sB}{|\mathcal{D}|} + \frac{RB}{|\mathcal{D}|} = \frac{(Es + R) \cdot B}{|\mathcal{D}|} = \frac{\text{\#steps} \cdot B}{|\mathcal{D}|},
\end{equation}
where $B$ is the batch size in studies and $|\mathcal{D}|$ the number of studies in the dataset. Although studies are drawn without replacement within an epoch, the expected number of draws is simply the total number of draws times the probability of a study being selected.

Each time study $S^i$ is sampled, $K$ of its $|S^i|$ videos are drawn without replacement, independently of earlier visits, so video $\mathbf{v}^i_j$ is drawn with probability $K/|S^i|$. The expected number of draws for any video $\mathbf{v}^i_j$ is thus given by
\begin{equation}
   \begin{aligned}
      \mathbb{E}[\text{draws of } \mathbf{v}^i_j] & = \mathbb{E}[\text{draws of } S^i] \cdot \frac{K}{|S^i|} \\
      & = \frac{\text{\#steps} \cdot B \cdot K}{|\mathcal{D}| \cdot |S^i|} .
    \end{aligned}
\end{equation}
$|\mathcal{D}|$ and $|S^i|$ are constant. As per \tableref{tab:pt-settings} we also fix \#steps and keep the product $B~\cdot~K$ constant. Therefore each video $\mathbf{v}^i_j$ has the same expected number of draws across all pretraining schemes, including \ac{vmaep}, where $K=1$. This holds for studies with at least $K$ videos. A study with fewer videos contributes all of them in every visit, so its videos are drawn less often than under \ac{vmaep}, by a factor of $|S^i|/K$.

\subsection{Shuffled studies}\label{app:shuffle}
We build $\mathcal{D}^{\text{shuffle}}$ by permuting videos across studies within each view type. Let $\mathcal{I}_t$ be the set of all slots (study $i$, position $j$) of the training set whose video $\mathbf{v}^i_j$ has view type $t$. For every view type $t$, we draw one random permutation $\pi_t$ of $\mathcal{I}_t$ and fill each slot $s \in \mathcal{I}_t$ with the video from slot $\pi_t(s)$. Every shuffled study thus keeps its number of videos and its composition of view types, but its videos come from different patients and no longer show the same heart. The control therefore breaks only study identity, not the view composition of a study. The permutation is drawn once before pretraining, ignores patient boundaries and is applied to the training split only. Probing, validation and test data are not shuffled. All other pretraining settings are identical to \ac{vlamae}.

\tableref{tab:controls} gives the results of the shuffled model discussed in \sectionref{sec:exp_controls}.

\begin{table}[htbp]
\floatconts
  {tab:controls}%
  {\caption{Shuffle control on MIMIC-IV-Echo \ac{lvef} ($R^2$), 8 probing views, tested on all videos of a study (up to 54). Mean $\pm$ std over 3 seeds. \emph{Same-study views}: whether the videos in pretraining come from the same study.}}%
  {\footnotesize\setlength{\tabcolsep}{3.5pt}
  \begin{tabular}{@{}lcccc@{}}
  \bfseries Model & \bfseries Same-study & \bfseries Ensemble & \bfseries Attn.\ probe & \bfseries Attn.\ probe\\
   & \bfseries views & \bfseries (CLS) & \bfseries (CLS) & \bfseries (all)\\
  \toprule
  \ac{vlamae}-8 & \checkmark & 0.698 $\pm$ 0.003 & 0.721 $\pm$ 0.009 & 0.787 $\pm$ 0.003 \\
  \ac{vlamae}-8-shuffled & \texttimes & $-$0.003 $\pm$ 0.002 & $-$0.006 $\pm$ 0.002 & 0.782 $\pm$ 0.007 \\
  \bottomrule
  \end{tabular}}
\end{table}

\subsection{Comparison with the original VideoMAE}\label{app:vanilla}
To check that \ac{vmaep} is a strong single-view baseline, we also pretrain the original \ac{vmae}~\cite{tong_videomae_2022}. It uses the same data, batch size and number of steps as \ac{vmaep}, but none of the three main modifications of \sectionref{sec:method_vmae}. It uses tube masking with a ratio of 90\%, where one spatial mask is shared across all temporal positions, and drops no frames. It receives no view information during pretraining. As for the baselines, we add a learnable view-type embedding to its tokens during probing. Since \ac{vmae} has no CLS token, we use the mean of its patch tokens instead, as for EchoJEPA and EchoFM.

\tableref{tab:vanilla} shows the results on MIMIC-IV-Echo \ac{lvef}. With the attentive probe over all tokens, \ac{vmaep} outperforms \ac{vmae} by 0.027 $R^2$. With one token per video, the two models perform similarly. Averaging the patch tokens of \ac{vmae} is on par with the CLS token of \ac{vmaep} for the ensemble and slightly better for the attentive probe. Our modifications thus improve the encoder overall, but they do not make the per-video token more informative. The large CLS gain of \ac{vlamae} therefore comes from multi-view pretraining, not from the modifications that both models share.

\begin{table}[htbp]
\floatconts
  {tab:vanilla}%
  {\caption{Original \ac{vmae} vs.\ \ac{vmaep} and \ac{vlamae}-8 on MIMIC-IV-Echo \ac{lvef} ($R^2$). 8 probing views, tested on all videos of a study (up to 54). Mean $\pm$ std over 3 seeds. Bold: best per column. \ac{vmae} has no CLS token, so its CLS columns use the mean of its patch tokens.}}%
  {\footnotesize\setlength{\tabcolsep}{3.5pt}
  \begin{tabular}{@{}lccc@{}}
  \bfseries Model & \bfseries Ensemble & \bfseries Attn.\ probe & \bfseries Attn.\ probe\\
   & \bfseries (CLS) & \bfseries (CLS) & \bfseries (all)\\
  \toprule
  \ac{vmae}     & 0.488 $\pm$ 0.012 & 0.697 $\pm$ 0.010 & 0.759 $\pm$ 0.009 \\
  \ac{vmaep}    & 0.493 $\pm$ 0.004 & 0.678 $\pm$ 0.007 & 0.786 $\pm$ 0.003 \\
  \ac{vlamae}-8 & \textbf{0.698 $\pm$ 0.003} & \textbf{0.721 $\pm$ 0.009} & \textbf{0.787 $\pm$ 0.003} \\
  \bottomrule
  \end{tabular}}
\end{table}

\section{Datasets and preprocessing}\label{app:preprocessing}
\paragraph{MIMIC-IV-Echo.}
MIMIC-IV-Echo~\cite{gow_mimic-iv-echo_2026,gow_mimic-iv-echo_scidata_2026} contains 7{,}243 \ac{tte} studies (289{,}821 videos, 23.8M frames) from 4{,}579 patients. It was collected at Beth Israel Deaconess Medical Center and is available on PhysioNet~\cite{pollard_physionet_2026}. We split it by patient into train (3{,}663 patients, 5{,}836 studies), validation (443 patients, 666 studies) and test (473 patients, 741 studies) sets, so that no patient appears in more than one split. Pretraining uses only the train split. The test split is used only for final evaluation. We keep B-mode and colour Doppler videos and discard still images, spectral Doppler and M-mode. At test time, we use at most 54 videos per study, which covers all available videos for 90\% of test studies. The downstream tasks are described in \appendixref{app:mimic_tasks}.

\paragraph{EchoNet-Pediatric.}
EchoNet-Pediatric~\cite{reddy_echonet-peds_2023} contains $112 \times 112$ apical four-chamber and parasternal short-axis videos with \ac{lvef} labels. We use folds 0--7 for training, fold 8 for validation and fold 9 for testing.

\paragraph{CAMUS.}
CAMUS~\cite{leclerc_camus_2019} contains apical two- and four-chamber sequences of 500 patients with \ac{lvef} labels. We use the provided train/validation/test split (400/50/50 patients).

\paragraph{Preprocessing.}
We preprocess each video as follows: (1) we remove the bottom 90 rows of each frame to exclude the ECG trace and heart-rate overlay, (2) we crop to the ultrasound region given by the DICOM \texttt{RegionLocation} field, and (3) we resize to $256 \times 256$ pixels, preserving the aspect ratio by padding. During training, we take random resized crops of $224 \times 224$ pixels. At validation and test time, we resize the full frame to $224 \times 224$.

\FloatBarrier
\section{Echocardiography interpretation tasks on MIMIC-IV-Echo}
\label{app:mimic_tasks}

We use the interpretation tasks of EchoPrime~\cite{vukadinovic_echoprime_2026} (their Table~2) on MIMIC-IV-Echo~\cite{gow_mimic-iv-echo_2026}. EchoPrime labels a study positive if a task-specific phrase appears in the free-text report, counting graded findings as positive from \emph{moderate} upwards. Their MIMIC phrases are not published, so we apply the same rule to the structured report fields of MIMIC-IV-Echo, one label per \ac{tte} study. We treat a study as having a structured report if its image-quality field (\texttt{technical\_quality}) is set, which the reporting software records in every report. Studies without it get no label for any task, so a blank field can only count as negative within an existing report. We deviate in two ways to reduce label noise: (i)~values such as ``not well seen'' or ``present, can't qualify'' get no label, and (ii)~for fields with an explicit ``normal'' option, a blank field gets no label rather than counting as negative. We keep binary tasks with at least 30 positives in both validation and test, which together with \ac{lvef} regression gives 10 tasks (\tableref{tab:mimic_tasks}).

\begin{table}[htbp]
\floatconts
  {tab:mimic_tasks}%
  {\caption{MIMIC-IV-Echo tasks. \emph{MIMIC field}: column of the MIMIC-IV-Echo structured measurements. $^\dagger$A blank field gives no label. For the other tasks, it counts as negative, as in EchoPrime. \emph{Train}/\emph{Val}/\emph{Test}: positives\,/\,labelled studies (binary) or labelled studies (regression).}}%
  {\footnotesize\setlength{\tabcolsep}{3pt}
  \begin{tabular}{@{}l l l r r r@{}}
  \bfseries Task & \bfseries MIMIC field & \bfseries Positive if & \bfseries Train & \bfseries Val & \bfseries Test\\
  \toprule
  \multicolumn{6}{@{}l}{\itshape Binary (\ac{auroc})}\\
  \midrule
  Pacemaker & \texttt{cath\_wire} & wire/lead in RA/RV & 278/5699 & 33/650 & 31/726\\
  RV syst.\ function$^\dagger$ & \texttt{rv\_function} & mod./sev. hypokin. & 347/5379 & 31/618 & 38/682\\
  LA dilation$^\dagger$ & \texttt{la\_size} & mod./severe & 1143/5259 & 129/610 & 137/672\\
  RA dilation$^\dagger$ & \texttt{ra\_size} & mod./severe ($\geq$6\,cm) & 669/4683 & 64/546 & 87/598\\
  Mitral annular calc. & \texttt{mac\_severity} & mod./severe & 642/5788 & 76/660 & 78/734\\
  Mitral regurg. & \texttt{mitral\_regurg} & $\geq$ mod.\ (2+) & 717/5774 & 63/660 & 85/733\\
  Aortic stenosis & \texttt{aortic\_stenosis} & mod./severe & 341/5758 & 31/655 & 46/732\\
  Tricuspid regurg. & \texttt{tricuspid\_regurg} & $\geq$ mod.\ (2+) & 813/5772 & 92/659 & 80/734\\
  Dilated IVC$^\dagger$ & \texttt{ivc} & $>$2.1\,cm & 361/1892 & 48/223 & 50/256\\
  \midrule
  \multicolumn{6}{@{}l}{\itshape Regression ($R^2$)}\\
  \midrule
  \ac{lvef}$^\dagger$ & \texttt{lvef} & -- & 3659 & 416 & 450\\
  \bottomrule
  \end{tabular}}
\end{table}

\FloatBarrier
\section{Probing and evaluation details}\label{app:finetuning}
\paragraph{Optimization.}
We train each head with three base learning rates ($4 \times 10^{-4}$, $8 \times 10^{-4}$, $1.6 \times 10^{-3}$) and three seeds, for 40 epochs (100 on CAMUS), and keep the epoch with the lowest validation loss. We use AdamW with $\beta = (0.9, 0.999)$, weight decay 0.05, gradient clipping 1.0 and bf16 mixed precision, with a global batch of 32 studies (8 per GPU on 4 GPUs). The base learning rates are scaled by $32/256$, giving peak learning rates of $5 \times 10^{-5}$, $10^{-4}$ and $2 \times 10^{-4}$. The learning rate rises linearly from half the peak over the first 10\% of steps and then follows a cosine decay to half the peak. An epoch is one pass over the labelled training studies. Binary tasks use binary cross-entropy without class weighting. \ac{lvef} uses an L1 loss on targets standardized with the training mean and standard deviation, and predictions are mapped back to \% for evaluation. The seeds 0, 1 and 2 change the head initialization, the data order, the sampling of videos and clips and the augmentation. We report the sample standard deviation over seeds. The frozen encoder includes the \ac{la} block of \ac{vlamae}, which processes the $K_{\text{probe}}$ sampled videos jointly during probing and all test videos of a study jointly at test time.

\paragraph{Baselines.}
All baselines receive our preprocessed videos (\appendixref{app:preprocessing}) and then apply the cropping and normalization of their original work. Since \ac{vmaep} and \ac{vlamae} contain a view-type embedding from pretraining, we add a learnable view-type embedding to the tokens of the baselines during probing. All other settings are identical to those of \ac{vmaep} and \ac{vlamae}. \tableref{tab:models} summarizes the backbones and pretraining data of all models.

\begin{table}[htbp]
\floatconts
  {tab:models}%
  {\caption{Model overview. $^\dagger$Publicly released model checkpoints, which exclude private data that was used in the respective papers.}}%
  {\footnotesize
  \begin{tabular}{@{}llrlc@{}}
  \bfseries Model & \bfseries Backbone & \bfseries Params & \bfseries Pretraining data & \bfseries Input\\
  \toprule
  EchoPrime   & MViTv2-S          & 35M  & Private, 12M videos  & $16{\times}224^2$\\
  EchoJEPA    & ViT-L             & 300M & MIMIC, all$^\dagger$ & $16{\times}224^2$\\
  EchoFM      & ViT-L             & 300M & Private, 103K videos$^\dagger$ & $32{\times}224^2$\\
  \ac{vmaep}   & ViT-B             & 88M  & MIMIC, train         & $16{\times}224^2$\\
  \ac{vlamae} & ViT-B + \ac{la}   & 95M  & MIMIC, train         & $16{\times}224^2$\\
  \bottomrule
  \end{tabular}}
\end{table}

\FloatBarrier
\section{Per-task results}\label{app:per_task}

\begin{table}[htbp]
\floatconts
  {tab:per_task}%
  {\caption{Per-task results for \sectionref{sec:exp_benchmark}. \acs{auroc} for the findings, $R^2$ and mean absolute error (MAE, in \% \ac{lvef}, lower is better) for \ac{lvef}. Mean $\pm$ std over 3 seeds. 8 probing views (2 for Pediatric and CAMUS). Each study is tested once with all its videos (up to 54). Bold: best model per task and aggregation head. Underlined: best over all models and aggregation heads. EchoJEPA and EchoFM use the mean of their patch tokens instead of a CLS token. EchoPrime has no patch tokens, so the attentive probe over all tokens does not apply.}}%
  {\scriptsize\setlength{\tabcolsep}{2.5pt}
  \begin{tabular}{@{}lccccc@{}}
  \bfseries Task & \bfseries EchoPrime & \bfseries EchoJEPA & \bfseries EchoFM & \bfseries \ac{vmaep} & \bfseries \ac{vlamae}\\
  \toprule
  \multicolumn{6}{@{}l}{\itshape Ensemble (CLS)}\\
  \midrule
  Pacemaker & \textbf{0.901 $\pm$ 0.001} & 0.808 $\pm$ 0.005 & 0.794 $\pm$ 0.008 & 0.794 $\pm$ 0.002 & 0.834 $\pm$ 0.004 \\
  RV syst.\ function & 0.918 $\pm$ 0.001 & 0.922 $\pm$ 0.001 & 0.878 $\pm$ 0.001 & 0.927 $\pm$ 0.001 & \textbf{0.946 $\pm$ 0.001} \\
  LA dilation & 0.899 $\pm$ 0.001 & 0.870 $\pm$ 0.001 & 0.826 $\pm$ 0.002 & 0.881 $\pm$ 0.001 & \textbf{0.917 $\pm$ 0.001} \\
  RA dilation & 0.829 $\pm$ 0.001 & 0.838 $\pm$ 0.000 & 0.750 $\pm$ 0.003 & 0.834 $\pm$ 0.001 & \textbf{0.896 $\pm$ 0.002} \\
  Mitral annular calc. & 0.905 $\pm$ 0.001 & 0.724 $\pm$ 0.002 & 0.744 $\pm$ 0.001 & 0.809 $\pm$ 0.001 & \textbf{0.910 $\pm$ 0.001} \\
  Mitral regurg. & \textbf{0.887 $\pm$ 0.001} & 0.833 $\pm$ 0.001 & 0.749 $\pm$ 0.009 & 0.819 $\pm$ 0.003 & 0.878 $\pm$ 0.001 \\
  Aortic stenosis & \textbf{0.979 $\pm$ 0.001} & 0.717 $\pm$ 0.009 & 0.717 $\pm$ 0.008 & 0.740 $\pm$ 0.022 & 0.842 $\pm$ 0.007 \\
  Tricuspid regurg. & 0.848 $\pm$ 0.001 & 0.803 $\pm$ 0.001 & 0.768 $\pm$ 0.003 & 0.803 $\pm$ 0.001 & \textbf{0.855 $\pm$ 0.001} \\
  Dilated IVC & \underline{\textbf{0.808 $\pm$ 0.002}} & 0.759 $\pm$ 0.005 & 0.654 $\pm$ 0.004 & 0.754 $\pm$ 0.001 & 0.785 $\pm$ 0.011 \\
  \ac{lvef} $R^2$ (MIMIC) & \textbf{0.715 $\pm$ 0.003} & 0.482 $\pm$ 0.004 & 0.266 $\pm$ 0.004 & 0.493 $\pm$ 0.004 & 0.698 $\pm$ 0.003 \\
  \ac{lvef} MAE (MIMIC) & \textbf{5.83 $\pm$ 0.05} & 7.87 $\pm$ 0.02 & 8.94 $\pm$ 0.02 & 7.77 $\pm$ 0.02 & 6.11 $\pm$ 0.06 \\
  \ac{lvef} $R^2$ (Pediatric) & \textbf{0.639 $\pm$ 0.005} & 0.144 $\pm$ 0.088 & 0.192 $\pm$ 0.012 & 0.306 $\pm$ 0.014 & 0.610 $\pm$ 0.005 \\
  \ac{lvef} MAE (Pediatric) & \textbf{4.63 $\pm$ 0.02} & 6.14 $\pm$ 0.14 & 5.82 $\pm$ 0.01 & 5.65 $\pm$ 0.01 & 4.79 $\pm$ 0.03 \\
  \ac{lvef} $R^2$ (CAMUS) & 0.331 $\pm$ 0.028 & 0.234 $\pm$ 0.006 & 0.470 $\pm$ 0.006 & 0.551 $\pm$ 0.001 & \textbf{0.611 $\pm$ 0.009} \\
  \ac{lvef} MAE (CAMUS) & 7.32 $\pm$ 0.11 & 8.39 $\pm$ 0.14 & 7.21 $\pm$ 0.09 & 6.27 $\pm$ 0.02 & \textbf{6.03 $\pm$ 0.04} \\
  \midrule
  \multicolumn{6}{@{}l}{\itshape Attn.\ probe (CLS)}\\
  \midrule
  Pacemaker & \textbf{0.921 $\pm$ 0.016} & 0.829 $\pm$ 0.018 & 0.833 $\pm$ 0.011 & 0.840 $\pm$ 0.027 & 0.829 $\pm$ 0.006 \\
  RV syst.\ function & 0.920 $\pm$ 0.003 & 0.919 $\pm$ 0.007 & 0.910 $\pm$ 0.007 & \textbf{0.946 $\pm$ 0.005} & 0.940 $\pm$ 0.010 \\
  LA dilation & 0.904 $\pm$ 0.003 & 0.898 $\pm$ 0.009 & 0.894 $\pm$ 0.002 & \textbf{0.911 $\pm$ 0.007} & 0.907 $\pm$ 0.005 \\
  RA dilation & 0.857 $\pm$ 0.004 & 0.840 $\pm$ 0.003 & 0.824 $\pm$ 0.004 & 0.847 $\pm$ 0.001 & \textbf{0.889 $\pm$ 0.006} \\
  Mitral annular calc. & \textbf{0.927 $\pm$ 0.003} & 0.765 $\pm$ 0.006 & 0.844 $\pm$ 0.010 & 0.854 $\pm$ 0.003 & 0.905 $\pm$ 0.013 \\
  Mitral regurg. & \textbf{0.904 $\pm$ 0.005} & 0.846 $\pm$ 0.006 & 0.830 $\pm$ 0.020 & 0.869 $\pm$ 0.003 & 0.871 $\pm$ 0.006 \\
  Aortic stenosis & \underline{\textbf{0.985 $\pm$ 0.001}} & 0.652 $\pm$ 0.031 & 0.825 $\pm$ 0.009 & 0.778 $\pm$ 0.018 & 0.824 $\pm$ 0.029 \\
  Tricuspid regurg. & \textbf{0.856 $\pm$ 0.002} & 0.821 $\pm$ 0.003 & 0.826 $\pm$ 0.007 & 0.848 $\pm$ 0.006 & 0.854 $\pm$ 0.008 \\
  Dilated IVC & \textbf{0.802 $\pm$ 0.006} & 0.739 $\pm$ 0.019 & 0.707 $\pm$ 0.011 & 0.773 $\pm$ 0.016 & 0.796 $\pm$ 0.008 \\
  \ac{lvef} $R^2$ (MIMIC) & \textbf{0.751 $\pm$ 0.007} & 0.617 $\pm$ 0.007 & 0.626 $\pm$ 0.008 & 0.678 $\pm$ 0.007 & 0.721 $\pm$ 0.009 \\
  \ac{lvef} MAE (MIMIC) & \textbf{5.36 $\pm$ 0.13} & 6.69 $\pm$ 0.09 & 6.57 $\pm$ 0.08 & 6.23 $\pm$ 0.04 & 5.84 $\pm$ 0.11 \\
  \ac{lvef} $R^2$ (Pediatric) & \textbf{0.733 $\pm$ 0.002} & 0.497 $\pm$ 0.035 & 0.596 $\pm$ 0.004 & 0.632 $\pm$ 0.014 & 0.685 $\pm$ 0.015 \\
  \ac{lvef} MAE (Pediatric) & \textbf{3.93 $\pm$ 0.04} & 5.13 $\pm$ 0.05 & 4.64 $\pm$ 0.06 & 4.52 $\pm$ 0.04 & 4.29 $\pm$ 0.15 \\
  \ac{lvef} $R^2$ (CAMUS) & 0.416 $\pm$ 0.030 & 0.519 $\pm$ 0.026 & 0.517 $\pm$ 0.022 & 0.620 $\pm$ 0.023 & \textbf{0.649 $\pm$ 0.013} \\
  \ac{lvef} MAE (CAMUS) & 6.92 $\pm$ 0.28 & 6.68 $\pm$ 0.11 & 6.80 $\pm$ 0.06 & \textbf{5.71 $\pm$ 0.16} & 5.80 $\pm$ 0.09 \\
  \midrule
  \multicolumn{6}{@{}l}{\itshape Attn.\ probe (all)}\\
  \midrule
  Pacemaker & -- & 0.945 $\pm$ 0.009 & 0.855 $\pm$ 0.009 & 0.968 $\pm$ 0.010 & \underline{\textbf{0.977 $\pm$ 0.006}} \\
  RV syst.\ function & -- & 0.956 $\pm$ 0.004 & 0.945 $\pm$ 0.002 & 0.957 $\pm$ 0.003 & \underline{\textbf{0.958 $\pm$ 0.005}} \\
  LA dilation & -- & 0.917 $\pm$ 0.008 & 0.907 $\pm$ 0.001 & \underline{\textbf{0.920 $\pm$ 0.003}} & \underline{\textbf{0.920 $\pm$ 0.002}} \\
  RA dilation & -- & 0.873 $\pm$ 0.018 & 0.859 $\pm$ 0.010 & 0.899 $\pm$ 0.002 & \underline{\textbf{0.911 $\pm$ 0.002}} \\
  Mitral annular calc. & -- & 0.939 $\pm$ 0.004 & 0.920 $\pm$ 0.004 & \underline{\textbf{0.954 $\pm$ 0.003}} & 0.949 $\pm$ 0.001 \\
  Mitral regurg. & -- & \underline{\textbf{0.966 $\pm$ 0.001}} & 0.949 $\pm$ 0.003 & 0.964 $\pm$ 0.002 & 0.964 $\pm$ 0.005 \\
  Aortic stenosis & -- & 0.960 $\pm$ 0.002 & 0.920 $\pm$ 0.006 & \textbf{0.970 $\pm$ 0.002} & 0.968 $\pm$ 0.002 \\
  Tricuspid regurg. & -- & 0.940 $\pm$ 0.004 & 0.913 $\pm$ 0.009 & 0.939 $\pm$ 0.007 & \underline{\textbf{0.947 $\pm$ 0.004}} \\
  Dilated IVC & -- & 0.756 $\pm$ 0.009 & 0.706 $\pm$ 0.012 & 0.747 $\pm$ 0.019 & \textbf{0.806 $\pm$ 0.024} \\
  \ac{lvef} $R^2$ (MIMIC) & -- & 0.771 $\pm$ 0.009 & 0.717 $\pm$ 0.014 & 0.786 $\pm$ 0.003 & \underline{\textbf{0.787 $\pm$ 0.003}} \\
  \ac{lvef} MAE (MIMIC) & -- & 5.23 $\pm$ 0.06 & 5.81 $\pm$ 0.14 & 5.11 $\pm$ 0.07 & \underline{\textbf{5.09 $\pm$ 0.04}} \\
  \ac{lvef} $R^2$ (Pediatric) & -- & 0.709 $\pm$ 0.013 & 0.674 $\pm$ 0.016 & 0.756 $\pm$ 0.003 & \underline{\textbf{0.779 $\pm$ 0.004}} \\
  \ac{lvef} MAE (Pediatric) & -- & 4.12 $\pm$ 0.13 & 4.29 $\pm$ 0.06 & 3.74 $\pm$ 0.02 & \underline{\textbf{3.66 $\pm$ 0.06}} \\
  \ac{lvef} $R^2$ (CAMUS) & -- & 0.668 $\pm$ 0.023 & 0.638 $\pm$ 0.015 & \underline{\textbf{0.714 $\pm$ 0.021}} & 0.702 $\pm$ 0.028 \\
  \ac{lvef} MAE (CAMUS) & -- & 5.32 $\pm$ 0.29 & 5.79 $\pm$ 0.02 & \underline{\textbf{5.19 $\pm$ 0.38}} & 5.24 $\pm$ 0.12 \\
  \bottomrule
  \end{tabular}}
\end{table}

\FloatBarrier
\section{Pretraining vs.\ probing views for all aggregation heads}\label{app:viewgrid}
\figureref{fig:grid} in \sectionref{sec:exp_views} shows MIMIC-IV-Echo \ac{lvef}. \figureref{fig:grid_full} shows all three tasks, and \tableref{tab:viewgrid} lists all values.

\begin{figure}[H]
\floatconts
  {fig:grid_full}
  {\caption{As \figureref{fig:grid}, for all three tasks (rows). Error bars: std over 3 seeds.}}
  {\includegraphics[width=\linewidth]{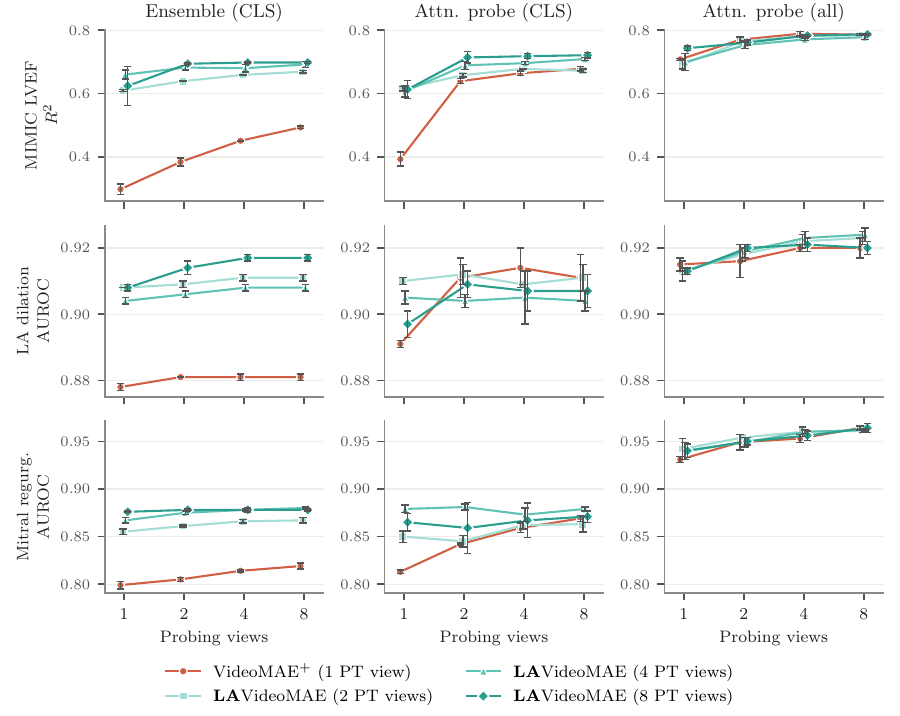}}
\end{figure}

\begin{table}[H]
\floatconts
  {tab:viewgrid}%
  {\caption{All results of \sectionref{sec:exp_views}: \ac{vmaep} and \ac{vlamae} pretrained with 2, 4 or 8 views, probed with 1, 2, 4 or 8 views per study and tested with all videos of a study (up to 54) on MIMIC-IV-Echo. Mean $\pm$ std over 3 seeds. Bold: best pretraining per task, aggregation head and number of probing views.}}%
  {\scriptsize\setlength{\tabcolsep}{3pt}
  \begin{tabular}{@{}llcccc@{}}
  \bfseries Task & \bfseries Model & \multicolumn{4}{c}{\bfseries Probing views}\\
   & & \bfseries 1 & \bfseries 2 & \bfseries 4 & \bfseries 8\\
  \toprule
  \multicolumn{6}{@{}l}{\itshape Ensemble (CLS)}\\
  \midrule
  \ac{lvef} ($R^2$) & \ac{vmaep} & 0.298 $\pm$ 0.017 & 0.384 $\pm$ 0.013 & 0.451 $\pm$ 0.001 & 0.493 $\pm$ 0.004 \\
   & \ac{vlamae}-2 & 0.609 $\pm$ 0.003 & 0.639 $\pm$ 0.000 & 0.659 $\pm$ 0.002 & 0.669 $\pm$ 0.004 \\
   & \ac{vlamae}-4 & \textbf{0.660 $\pm$ 0.014} & 0.682 $\pm$ 0.007 & 0.680 $\pm$ 0.012 & 0.692 $\pm$ 0.009 \\
   & \ac{vlamae}-8 & 0.624 $\pm$ 0.061 & \textbf{0.694 $\pm$ 0.003} & \textbf{0.698 $\pm$ 0.001} & \textbf{0.698 $\pm$ 0.003} \\
  \addlinespace
  LA dilation (\acs{auroc}) & \ac{vmaep} & 0.878 $\pm$ 0.001 & 0.881 $\pm$ 0.000 & 0.881 $\pm$ 0.001 & 0.881 $\pm$ 0.001 \\
   & \ac{vlamae}-2 & \textbf{0.908 $\pm$ 0.000} & 0.909 $\pm$ 0.001 & 0.911 $\pm$ 0.001 & 0.911 $\pm$ 0.001 \\
   & \ac{vlamae}-4 & 0.904 $\pm$ 0.001 & 0.906 $\pm$ 0.001 & 0.908 $\pm$ 0.001 & 0.908 $\pm$ 0.001 \\
   & \ac{vlamae}-8 & \textbf{0.908 $\pm$ 0.001} & \textbf{0.914 $\pm$ 0.002} & \textbf{0.917 $\pm$ 0.001} & \textbf{0.917 $\pm$ 0.001} \\
  \addlinespace
  Mitral regurg.\ (\acs{auroc}) & \ac{vmaep} & 0.799 $\pm$ 0.004 & 0.805 $\pm$ 0.002 & 0.814 $\pm$ 0.001 & 0.819 $\pm$ 0.003 \\
   & \ac{vlamae}-2 & 0.855 $\pm$ 0.003 & 0.861 $\pm$ 0.001 & 0.866 $\pm$ 0.002 & 0.867 $\pm$ 0.003 \\
   & \ac{vlamae}-4 & 0.867 $\pm$ 0.003 & 0.875 $\pm$ 0.002 & \textbf{0.878 $\pm$ 0.001} & \textbf{0.880 $\pm$ 0.001} \\
   & \ac{vlamae}-8 & \textbf{0.876 $\pm$ 0.001} & \textbf{0.878 $\pm$ 0.001} & \textbf{0.878 $\pm$ 0.002} & 0.878 $\pm$ 0.001 \\
  \midrule
  \multicolumn{6}{@{}l}{\itshape Attn.\ probe (CLS)}\\
  \midrule
  \ac{lvef} ($R^2$) & \ac{vmaep} & 0.393 $\pm$ 0.022 & 0.639 $\pm$ 0.008 & 0.664 $\pm$ 0.007 & 0.678 $\pm$ 0.007 \\
   & \ac{vlamae}-2 & \textbf{0.615 $\pm$ 0.007} & 0.658 $\pm$ 0.006 & 0.678 $\pm$ 0.000 & 0.672 $\pm$ 0.006 \\
   & \ac{vlamae}-4 & 0.607 $\pm$ 0.018 & 0.689 $\pm$ 0.013 & 0.696 $\pm$ 0.005 & 0.709 $\pm$ 0.004 \\
   & \ac{vlamae}-8 & 0.613 $\pm$ 0.028 & \textbf{0.714 $\pm$ 0.018} & \textbf{0.718 $\pm$ 0.008} & \textbf{0.721 $\pm$ 0.009} \\
  \addlinespace
  LA dilation (\acs{auroc}) & \ac{vmaep} & 0.891 $\pm$ 0.001 & 0.911 $\pm$ 0.006 & \textbf{0.914 $\pm$ 0.006} & \textbf{0.911 $\pm$ 0.007} \\
   & \ac{vlamae}-2 & \textbf{0.910 $\pm$ 0.001} & \textbf{0.912 $\pm$ 0.003} & 0.909 $\pm$ 0.000 & \textbf{0.911 $\pm$ 0.004} \\
   & \ac{vlamae}-4 & 0.905 $\pm$ 0.002 & 0.904 $\pm$ 0.002 & 0.905 $\pm$ 0.008 & 0.904 $\pm$ 0.003 \\
   & \ac{vlamae}-8 & 0.897 $\pm$ 0.004 & 0.909 $\pm$ 0.004 & 0.907 $\pm$ 0.006 & 0.907 $\pm$ 0.005 \\
  \addlinespace
  Mitral regurg.\ (\acs{auroc}) & \ac{vmaep} & 0.813 $\pm$ 0.002 & 0.842 $\pm$ 0.001 & 0.859 $\pm$ 0.005 & 0.869 $\pm$ 0.003 \\
   & \ac{vlamae}-2 & 0.850 $\pm$ 0.006 & 0.845 $\pm$ 0.006 & 0.862 $\pm$ 0.004 & 0.863 $\pm$ 0.008 \\
   & \ac{vlamae}-4 & \textbf{0.879 $\pm$ 0.004} & \textbf{0.881 $\pm$ 0.003} & \textbf{0.873 $\pm$ 0.007} & \textbf{0.879 $\pm$ 0.002} \\
   & \ac{vlamae}-8 & 0.865 $\pm$ 0.009 & 0.859 $\pm$ 0.027 & 0.867 $\pm$ 0.018 & 0.871 $\pm$ 0.006 \\
  \midrule
  \multicolumn{6}{@{}l}{\itshape Attn.\ probe (all)}\\
  \midrule
  \ac{lvef} ($R^2$) & \ac{vmaep} & 0.708 $\pm$ 0.003 & \textbf{0.770 $\pm$ 0.008} & \textbf{0.789 $\pm$ 0.007} & 0.786 $\pm$ 0.003 \\
   & \ac{vlamae}-2 & 0.692 $\pm$ 0.015 & 0.765 $\pm$ 0.003 & 0.781 $\pm$ 0.004 & 0.785 $\pm$ 0.002 \\
   & \ac{vlamae}-4 & 0.699 $\pm$ 0.027 & 0.753 $\pm$ 0.010 & 0.771 $\pm$ 0.004 & 0.778 $\pm$ 0.008 \\
   & \ac{vlamae}-8 & \textbf{0.743 $\pm$ 0.007} & 0.761 $\pm$ 0.008 & 0.783 $\pm$ 0.003 & \textbf{0.787 $\pm$ 0.003} \\
  \addlinespace
  LA dilation (\acs{auroc}) & \ac{vmaep} & \textbf{0.915 $\pm$ 0.002} & 0.916 $\pm$ 0.005 & 0.920 $\pm$ 0.001 & 0.920 $\pm$ 0.003 \\
   & \ac{vlamae}-2 & 0.913 $\pm$ 0.003 & 0.918 $\pm$ 0.002 & 0.922 $\pm$ 0.002 & 0.923 $\pm$ 0.002 \\
   & \ac{vlamae}-4 & 0.913 $\pm$ 0.001 & 0.919 $\pm$ 0.002 & \textbf{0.923 $\pm$ 0.002} & \textbf{0.924 $\pm$ 0.002} \\
   & \ac{vlamae}-8 & 0.913 $\pm$ 0.001 & \textbf{0.920 $\pm$ 0.001} & 0.921 $\pm$ 0.002 & 0.920 $\pm$ 0.002 \\
  \addlinespace
  Mitral regurg.\ (\acs{auroc}) & \ac{vmaep} & 0.931 $\pm$ 0.003 & 0.949 $\pm$ 0.008 & 0.953 $\pm$ 0.004 & \textbf{0.964 $\pm$ 0.002} \\
   & \ac{vlamae}-2 & \textbf{0.942 $\pm$ 0.011} & \textbf{0.954 $\pm$ 0.000} & \textbf{0.960 $\pm$ 0.005} & 0.961 $\pm$ 0.002 \\
   & \ac{vlamae}-4 & 0.940 $\pm$ 0.009 & 0.949 $\pm$ 0.005 & \textbf{0.960 $\pm$ 0.002} & 0.962 $\pm$ 0.001 \\
   & \ac{vlamae}-8 & 0.940 $\pm$ 0.007 & 0.950 $\pm$ 0.004 & 0.956 $\pm$ 0.005 & \textbf{0.964 $\pm$ 0.005} \\
  \bottomrule
  \end{tabular}}
\end{table}

\section{Limitations}\label{app:limitations}
We pretrain each configuration once, so the reported standard deviations cover only the probing seeds and not the variation between pretraining runs. All our models use a \ac{vit}-B with 16 frames per clip and are pretrained on fewer than 6{,}000 studies. \ac{vlamae} sees at most 8 views per study during pretraining but up to 54 at test time. The \ac{la} block exchanges only CLS tokens. Routing patch tokens through it may change the conclusions. The labels for the MIMIC-IV-Echo findings are derived from structured report fields and are therefore noisier than expert annotations. The baselines differ from our models in backbone and pretraining data, and EchoJEPA was pretrained on our test split, so they serve as reference points only. Finally, CLS-based aggregation of \ac{vlamae} still falls short of all-token aggregation on several tasks, for example mitral regurgitation (\acs{auroc} 0.878 vs.\ 0.964 with ensembling and the attentive probe over all tokens).

\end{document}